\pdfoutput=1
\ifdefined\pdfminorversion\pdfminorversion=5\relax\fi
\RequirePackage[T1]{fontenc}
\documentclass[letterpaper, 10 pt, conference]{ieeeconf}
\IEEEoverridecommandlockouts
\usepackage[T1]{fontenc}
\usepackage{graphicx,amsmath,amssymb,booktabs,array,multirow,xcolor}
\usepackage{tabularx,colortbl}
\newcolumntype{Y}{>{\centering\arraybackslash}X}
\colorlet{rankfirst}{red!40}
\colorlet{ranksecond}{orange!40}
\colorlet{rankthird}{yellow!40}
\newcommand{\first}[1]{\cellcolor{rankfirst}#1}
\newcommand{\second}[1]{\cellcolor{ranksecond}#1}
\newcommand{\third}[1]{\cellcolor{rankthird}#1}
\definecolor{oursred}{RGB}{196,60,57}
\definecolor{baseblue}{RGB}{53,121,177}
\definecolor{baseochre}{RGB}{181,138,43}
\usepackage{tikz}
\usetikzlibrary{arrows.meta,positioning,calc}
\usepackage[hidelinks]{hyperref}

\makeatletter\newcommand\teasercaption{\def\@captype{figure}\caption}\makeatother
\newcommand{\pending}[1]{\textcolor{red}{{\normalfont\sffamily [pending: #1]}}}

\newlength{\qH}\newlength{\qW}\newlength{\qL}\newlength{\qG}\newlength{\qM}\newlength{\qCH}\newlength{\qCW}
\newcommand{\qcell}[2]{\vbox{\offinterlineskip\hbox{#1}\hbox to \qW{\hss\footnotesize\vrule height 7.5pt depth 2.5pt width 0pt #2\hss}}}
\definecolor{planblue}{RGB}{28,87,130}
\definecolor{allocgreen}{RGB}{37,112,81}
\hypersetup{pdftitle={UHR-GS: Which Gaussians to Add in 3D Gaussian Splatting from Ultra-High Resolution Aerial Images},pdfauthor={Sunjae Jeong, Heejin Yun, Haesung Park, Songwon Lim, Jaeseung Kim}}
\title{UHR-GS: Which Gaussians to Add in 3D Gaussian Splatting from Ultra-High Resolution Aerial Images}
\author{Sunjae Jeong$^{\dagger}$ \qquad Heejin Yun$^{*}$ \qquad Haesung Park$^{*}$ \qquad Songwon Lim$^{*}$ \qquad Jaeseung Kim\\
MOBILTECH\\
{\tt\small \{sunj, heejin0624, haesung.park, swlim, jason.kim\}@mobiltech.io}}
\begin{document}
\twocolumn[{%
\renewcommand\twocolumn[1][]{#1}%
\maketitle
\vspace{-12pt}%
\begin{center}
\setlength{\qL}{10pt}%
\setlength{\qG}{2pt}%
\setlength{\qM}{4pt}%
\setlength{\qCH}{\dimexpr\qL+\qG\relax}%
\setlength{\qH}{0.1550119\dimexpr\textwidth-1.530612\qCH-\qM-\qG\relax}%
\setlength{\qW}{1.694946\qH}%
\setlength{\qCH}{\dimexpr2\qH+\qL+\qG\relax}%
\setlength{\qCW}{1.530612\qCH}%
\begin{tikzpicture}[inner sep=0pt]%
\node[anchor=north west] at (0,0) {\includegraphics[width=\qCW,height=\qCH]{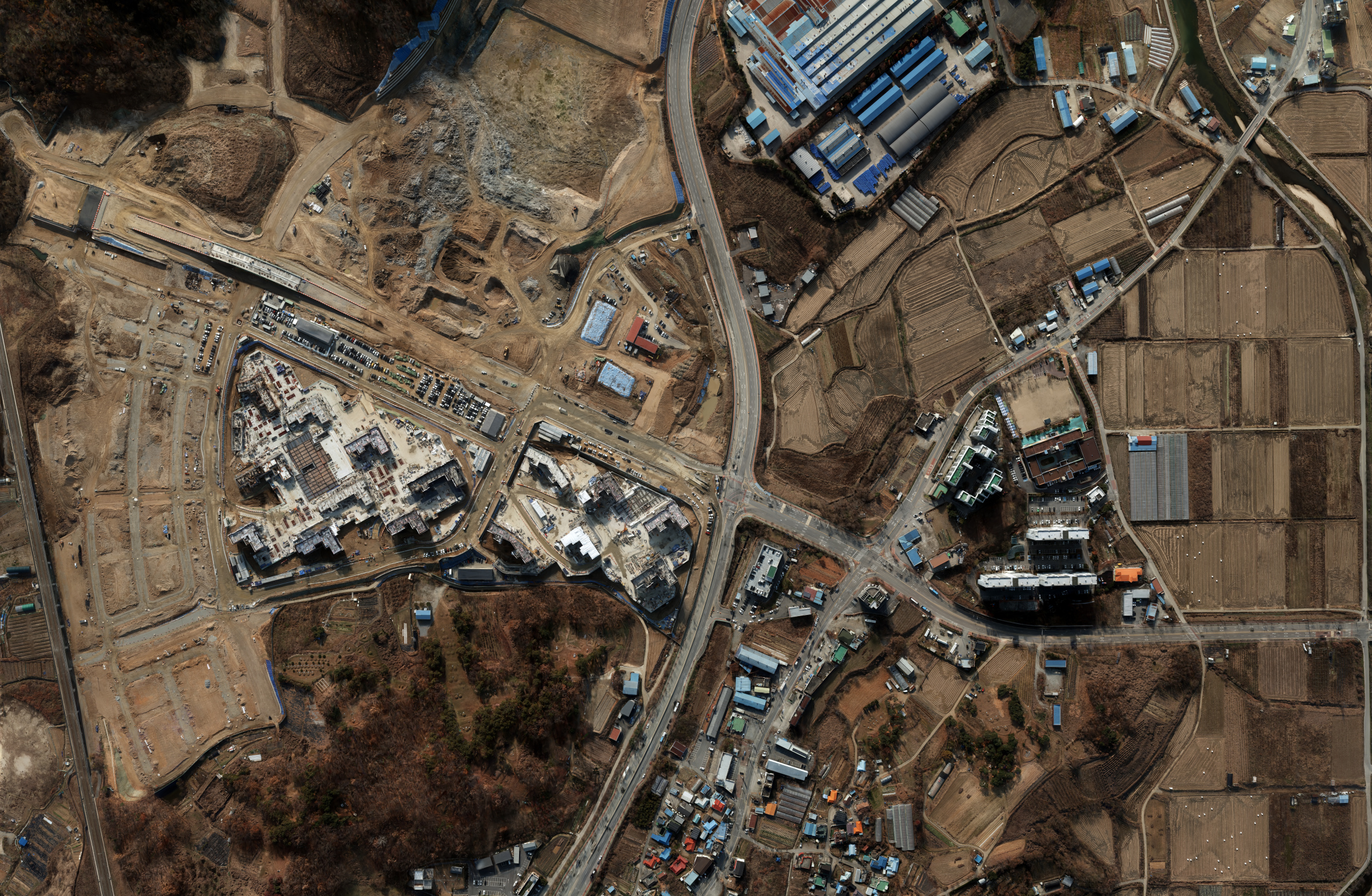}};%
\node[anchor=north west] at ({\qCW+\qM},0) {\qcell{\includegraphics[width=\qW,height=\qH]{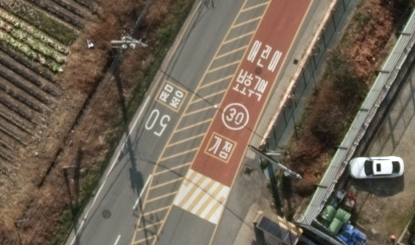}}{GT}};%
\node[anchor=north west] at ({\qCW+\qM+\qW+\qG},0) {\qcell{\includegraphics[width=\qW,height=\qH]{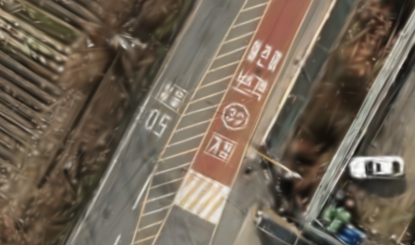}}{InfiniGS}};%
\node[anchor=north west] at ({\qCW+\qM},{-\qH-\qL-\qG}) {\qcell{\includegraphics[width=\qW,height=\qH]{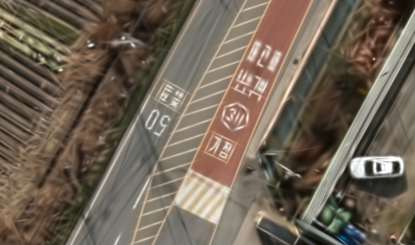}}{BoundedGS}};%
\node[anchor=north west] at ({\qCW+\qM+\qW+\qG},{-\qH-\qL-\qG}) {\qcell{\includegraphics[width=\qW,height=\qH]{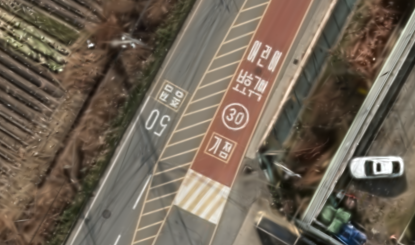}}{\textbf{UHR-GS (Ours)}}};%
\coordinate (bt) at ({0.687695*\qCW},{-0.514500*\qCH});%
\coordinate (bb) at ({0.687695*\qCW},{-0.536163*\qCH});%
\draw[white,opacity=0.85,line width=1.4pt] ({0.663720*\qCW},{-0.514500*\qCH}) rectangle (bb);%
\draw[red,line width=0.7pt] ({0.663720*\qCW},{-0.514500*\qCH}) rectangle (bb);%
\draw[white,opacity=0.85,line width=1.6pt] (bt) -- ({\qCW+\qM},0) (bb) -- ({\qCW+\qM},-\qCH);%
\draw[red,line width=0.8pt,dash pattern=on 3pt off 2pt] (bt) -- ({\qCW+\qM},0) (bb) -- ({\qCW+\qM},-\qCH);%
\node[anchor=south west,fill=black,fill opacity=0.55,text opacity=1,text=white,rounded corners=1.5pt,inner sep=3pt,align=left,font=\scriptsize] at (4pt,{-\qCH+4pt}) {\textbf{UHR-GS rendering}\\Image size: 17310\,$\times$\,11310\\PSNR: 24.10 dB, LPIPS: 0.1896};%
\end{tikzpicture}
\teasercaption{\textbf{Detail at ultra-high resolution.} A Falcon test view of $196$M pixels rendered by UHR-GS, and the boxed region in the test image (GT) and for each method, all trained on one $24$ GiB GPU. UHR-GS renders the letters of the road marking and even the manholes on the road sharply, whereas InfiniGS and BoundedGS blur them. It also renders the area around these details with far fewer artifacts.}
\label{fig:teaser}
\end{center}
\vspace{-2pt}
}]
\thispagestyle{empty}\pagestyle{empty}
{\renewcommand{\thefootnote}{}\footnotetext{$^{*}$Equal contribution.}
\footnotetext{$^{\dagger}$Corresponding author.}
\footnotetext{This work has been submitted to the IEEE for possible publication. Copyright may be transferred without notice, after which this version may no longer be accessible.}}
\begin{abstract}
3D Gaussian Splatting (3DGS) is typically trained on images of about one megapixel.
Aerial images can have hundreds of times as many pixels.
Recent methods save GPU memory by rendering images in blocks or limiting the number of Gaussians.
At ultra-high resolution, scene details can outnumber the Gaussians that fit in memory.
To our knowledge, this is the first analysis of 3DGS on images exceeding 300 megapixels.
We find that scoring positions independently during densification can concentrate new Gaussians on a few details while leaving others blurred.
UHR-GS ranks candidates by their marginal gain, the additional error reduction each provides given those already selected.
We estimate these gains in two rounds from the mean residual computed in one pass over the training views.
At equal Gaussian counts, UHR-GS outperforms the individual scoring rules we tested.
On one RTX 3090, UHR-GS reduces mean LPIPS by $25\%$ to $35\%$ relative to BoundedGS on three aerial datasets with 61 to 340 megapixels per image.
It also improves F1 scores for thin, bright ground features such as road markings.
\end{abstract}
\begin{keywords}
Mapping, computer vision for automation.
\end{keywords}
\section{Introduction}\label{sec:intro}
3D Gaussian Splatting (3DGS)~\cite{kerbl2023gaussiansplatting} represents a scene with 3D Gaussians and renders new views in real time, and robotic systems use these models as their maps~\cite{keetha2024splatam,hong2024livgaussmap}.
Maps of large areas, such as the HD maps of automated driving, are also made from aerial surveys~\cite{deepaerialmapper2024}.
Such maps need details of a few centimeters, such as road markings and manholes.
A survey is therefore flown at a fixed ground sampling distance (GSD) of a few centimeters, so it uses large-format cameras~\cite{leberl2003ultracam} with as many pixels as possible.
These cameras capture images with tens to hundreds of times more pixels than the images of about 1M pixels on which 3DGS is commonly trained~\cite{retinags2024}.
We call them ultra-high resolution (UHR) images (Fig.~\ref{fig:teaser}).
Training on them exceeds GPU memory, so recent methods render each image in blocks~\cite{liu2026infinigs}, keep the Gaussians in CPU memory~\cite{clm2026,gsscale2026}, or limit their number~\cite{boundedgs2026}.
We call these methods \emph{memory-bounded}.
Memory then bounds the number of Gaussians, so the more detail the images hold, the more it matters which Gaussians are added.

To decide which Gaussians to add, densification gives each candidate position a score and adds Gaussians where the score is high.
The scores take different forms, such as the gradient of an existing Gaussian~\cite{kerbl2023gaussiansplatting,ye2024absgs}, the error in the footprint of a Gaussian~\cite{rotabulo2024revising,fast2026}, and the error of a pixel~\cite{conegs2025,diet2026,supergs2025}.
Whatever its form, each score measures the error at one position alone, without the other Gaussians that are added in the same step.
We call such a score an \emph{individual score}.
An individual score is adequate when there are enough Gaussians for every detail, as at about 1M pixels.

At UHR, however, the details outnumber the Gaussians that fit in GPU memory.
Consider a detail with a large error, such as the edge of a road marking.
Every position on it has a high individual score, so densification adds Gaussians at many of these positions, although a few would explain the detail.
Each of these Gaussians is justified alone, but together they are redundant, and each redundant Gaussian is missing from another detail.
The model then loses detail, as Fig.~\ref{fig:teaser} shows for the letters of a road marking.

How much detail is lost in this way has not been measured at UHR.
Such images are rarely available.
The largest images on which InfiniGS~\cite{liu2026infinigs} trains 3DGS at full resolution have about $80$M pixels.
We therefore first analyze 3DGS on three aerial datasets with up to $340$M pixels per image, two of which we acquired ourselves.
The analysis shows that more Gaussians improve the test views only at UHR, and that they still do so beyond the memory of one GPU.
It also shows that the Gaussians with the highest individual scores are worse than Gaussians placed uniformly without any score.
The two tie where there are enough Gaussians for every detail.

These findings point to a principle.
A new Gaussian should be scored by the error reduction that it adds beyond the Gaussians selected before it, not by the error at its position alone.
We call this reduction its \emph{marginal gain}.
Following this principle, we present UHR-GS, which ranks candidate Gaussians by their marginal gain and adds them to a model trained by a memory-bounded method.
A candidate on a detail that is already explained has little marginal gain, so the next Gaussian is placed on another detail.

Computing the marginal gain is the main difficulty.
Rendering the training views for every candidate is infeasible at UHR.
For the squared error and new Gaussians on the scene surface, we show that the gain depends on the views only through the mean of their signed residuals.
We compute this \emph{mean residual} in one pass over the views and rank all candidates on it.
We also add as many Gaussians as GPU memory allows, a number that we plan before we train them.

Our contributions are as follows:
\begin{itemize}
\item We present, to our knowledge, the first analysis of 3DGS on images of more than $300$M pixels.
\item We introduce UHR-GS, which selects new Gaussians by their marginal gain, computed from one mean residual, and adds as many as GPU memory allows.
\item We show that UHR-GS improves models trained by three memory-bounded methods and achieves the best LPIPS on three aerial datasets using a single RTX 3090 GPU.
We also evaluate how well UHR-GS preserves fine ground features relevant to HD~mapping.
\end{itemize}
\section{Related Work}\label{sec:related}
\subsection{Training on UHR Images}
Block-based methods~\cite{lin2024vastgaussian,liu2024citygaussian,vdgs2026} divide the scene into blocks, but in their aerial experiments they downsample the images and thus lose the detail of the survey.
Other systems distribute the full model over several GPUs~\cite{retinags2024,grendel2025} or store its Gaussians in CPU memory~\cite{clm2026,gsscale2026}.
The authors of RetinaGS and GS-Scale report that more Gaussians improve their models at high resolution.
Within one GPU, InfiniGS~\cite{liu2026infinigs} renders each image in blocks, Sun et al.~\cite{sun2025uhr} partition object space and image space, HRGS~\cite{hrgs2025} refines blocks of a coarse model, and BoundedGS~\cite{boundedgs2026} bounds the rendering memory and the number of Gaussians.
These methods bound the memory of training or the number of Gaussians and leave it to the densification of 3DGS to choose which Gaussians to add.
UHR-GS keeps this bound and makes this choice for the models that they train.

\subsection{Densification Scores}
The densification of 3DGS~\cite{kerbl2023gaussiansplatting} clones or splits a Gaussian when the view-space gradient of its position is large.
Later methods score a Gaussian by absolute gradients~\cite{ye2024absgs}, by the error in its footprint~\cite{rotabulo2024revising,fast2026}, or by the change of the loss under a split or a birth~\cite{wang2025steepgs,birthdeath2026}.
Others score pixels.
ConeGS~\cite{conegs2025} and Gaussians on a Diet~\cite{diet2026} insert new Gaussians along the rays of pixels sampled or selected by their error.
SuperGS~\cite{supergs2025} and ConFi-GS~\cite{configs2026} insert them at pixels that are marked as high-error in enough views or whose detail is stable across views.
These scores differ in form, but each is an individual score, whereas UHR-GS ranks a candidate by what it adds beyond the others.

\subsection{Redundancy and Subset Selection}
The Gaussians of 3DGS overlap in some regions and are too sparse in others, so Mini-Splatting~\cite{fang2024minisplatting} redistributes them after they have been added, and EfficientGS~\cite{efficientgs2024} densifies only key Gaussians and prunes redundant ones in high-resolution aerial scenes.
Budgeted methods fix how many Gaussians are added, as a given number~\cite{mallick2024taming3dgs,kheradmand2024mcmc}, a peak number~\cite{diet2026}, or a number from the coverage of the scene~\cite{tailorgs2026}, but they still select them by individual scores.
Subset selection instead selects each element by what it adds to the elements already selected~\cite{das2011submodular}.
Matching pursuit~\cite{mallat1993pursuit} applies it to signal approximation and removes from the signal the part explained by each selected atom.
UHR-GS brings this selection to 3DGS, so it accounts for the overlap when it selects the Gaussians and sets their number from GPU memory.
\section{Preliminaries}\label{sec:prelim}
3DGS~\cite{kerbl2023gaussiansplatting} renders a pixel by blending the Gaussians that cover it from front to back, each in proportion to its alpha. The alpha is the opacity multiplied by the projected 2D Gaussian at the pixel.
Training alternates optimization with densification.
We consider one densification step, in which a trained model receives $K$ new Gaussians.
A candidate $j$ is a possible new Gaussian, given by a position and a scale on the scene surface, and $\mathcal J$ is the set of all candidates.
For a set $S$ of candidates, the gain $G(S)$ is the reduction of the squared error over all training views when these Gaussians are added with their best colors and opacities.
We use the squared error only to select and initialize the Gaussians, and fine-tuning uses the loss of 3DGS.
The best addition solves
\begin{equation}
\max_{S\subseteq\mathcal J}\;G(S)\quad\text{with}\quad|S|=K.
\label{eq:objective}
\end{equation}
There are too many sets to search directly, so densification instead scores each candidate separately and adds those with the highest scores.
Such an individual score measures at best the gain of a candidate that is added alone.
We call this gain its \emph{individual gain}.
By a \emph{detail}, we mean a structure of the images that can be explained by one new Gaussian, such as a segment of a road marking.
When no two candidates explain the same detail, their gains add up, and the candidates with the highest individual gains solve \eqref{eq:objective}.
When several candidates explain the same detail, their gains do not add up, and this choice can be far from the best one.
\section{Analysis of 3DGS at Ultra-High Resolution}\label{sec:analysis}
Whether the highest individual scores are a good choice depends on how many candidates explain the same detail.
On the datasets of Table~\ref{tab:data}, each named after its camera, and with the setup of Sec.~\ref{sec:setup}, we first test whether the details outnumber the Gaussians that fit in GPU memory, and then how densification selects them.
\subsection{Gaussian Budget and Image Size}\label{sec:binds}
\begin{table}[!t]
\centering\footnotesize
\caption{Aerial Datasets of UHR Images}
\label{tab:data}
\setlength{\tabcolsep}{1pt}
\begin{tabular*}{\linewidth}{@{\extracolsep{\fill}}lcccc@{}}
\toprule
Camera & Image size & Pixels & GSD & Views\\
\midrule
RCD30~\cite{zolanvari2019dublincity} & $9000\times6732$ & $61$M & $3.4$ cm & $103$/$15$\\
Falcon\textsuperscript{*} & $17310\times11310$ & $196$M & $9.1$ cm & $54$/$6$\\
Eagle Mark 2 (EM~II)\textsuperscript{*} & $23010\times14790$ & $340$M & $8.7$ cm & $24$/$6$\\
\bottomrule
\end{tabular*}
\par\vspace{2pt}{\raggedleft\textsuperscript{*}In-house dataset, not publicly available.\par}
\end{table}
\begin{table}[!t]
\centering\footnotesize
\caption{Effect of a Larger Gaussian Budget on BoundedGS}
\label{tab:budget}
\setlength{\tabcolsep}{1pt}
\def\hd#1{{\fontsize{6.5}{7.8}\selectfont #1}}%
\begin{tabular*}{\linewidth}{@{\extracolsep{\fill}}lcccccc@{}}
\toprule
 & & & \multicolumn{2}{c}{\hd{Training views}} & \multicolumn{2}{c}{\hd{Test views}}\\
\cmidrule(lr){4-5}\cmidrule(lr){6-7}
 & \hd{Pixels} & \hd{Gaussians (M)} & \hd{$\Delta$LPIPS\,($\downarrow$)} & \hd{$\Delta$SSIM\,($\uparrow$)} & \hd{$\Delta$LPIPS\,($\downarrow$)} & \hd{$\Delta$SSIM\,($\uparrow$)}\\
\midrule
\multirow{3}{*}{\rotatebox{90}{RCD30}} & 1M & 12.0$\to$16.5 & $-0.0018$ & $+0.0022$ & $+0.0020$ & $-0.0029$\\
 & 1M (forced) & 12.0$\to$24.9 & $-0.0031$ & $+0.0042$ & $+0.0012$ & $-0.0041$\\
 & 61M & 12.0$\to$25.0 & $-0.0346$ & $+0.0148$ & {\boldmath$-0.0284$} & $+0.0039$\\
\midrule
\multirow{3}{*}{\rotatebox{90}{Falcon}} & 1M & 14.5$\to$17.3 & $-0.0002$ & $+0.0005$ & $+0.0016$ & $-0.0002$\\
 & 1M (forced) & 14.5$\to$24.0 & $-0.0003$ & $+0.0010$ & $+0.0032$ & $-0.0051$\\
 & 196M & 14.5$\to$24.0 & $-0.0528$ & $+0.0425$ & {\boldmath$-0.0484$} & $+0.0284$\\
\midrule
\multirow{3}{*}{\rotatebox{90}{EM~II}} & 1M & 9.4$\to$10.5 & $0.0000$ & $+0.0001$ & $+0.0019$ & $+0.0016$\\
 & 1M (forced) & 9.4$\to$22.5 & $-0.0002$ & $+0.0006$ & $+0.0033$ & $-0.0029$\\
 & 340M & 13.0$\to$22.5 & $-0.0561$ & $+0.0481$ & {\boldmath$-0.0490$} & $+0.0270$\\
\bottomrule
\end{tabular*}
\end{table}
If the Gaussians suffice for every detail, more Gaussians only fit the training views more closely.
If the details outnumber them, more Gaussians also improve the test views.
To test which case holds on the datasets of Table~\ref{tab:data}, we trained BoundedGS~\cite{boundedgs2026} at about 1M pixels and at full resolution, with a smaller and a larger Gaussian budget (Table~\ref{tab:budget}).
BoundedGS densifies up to this budget, which bounds the peak numbers of Table~\ref{tab:budget}, and then prunes half of the Gaussians, so a model with a budget of $25$M holds $12.5$M.
We evaluated each model at its training resolution.

At about 1M pixels, the larger budget only improved the fit to the training views, and the test LPIPS became worse on all three datasets.
Forcing densification to fill the larger budget improved this fit further without helping the test views (forced rows).
At full resolution, in contrast, $82\%$ to $92\%$ of the LPIPS gain on the training views carried over to the test views (bold).
The details thus outnumber the Gaussians at full resolution but not at about 1M pixels.

This gain continues beyond the memory of one $24$ GiB GPU, which holds all runs of Table~\ref{tab:budget} and runs out near $30$M Gaussians on every dataset.
We trained BoundedGS past this limit with its optimizer state in CPU memory, to budgets of $35$M Gaussians on RCD30 and $36$M on Falcon and EM~II.
These models had a lower LPIPS than the largest ones within the GPU on every test view of all three datasets.
At UHR, the detail of a model is therefore limited by GPU memory, not by the images.
It then matters whether densification fills this memory with Gaussians that explain different details.

\begin{figure}[!h]
\centering
\includegraphics[width=\columnwidth]{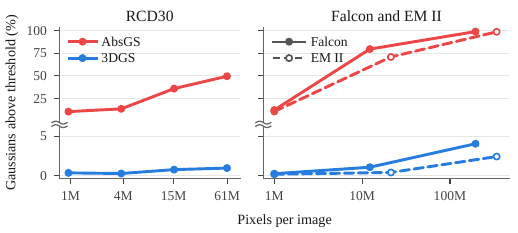}
\caption{\textbf{Gaussians above the densification thresholds.} Share of the Gaussians in BoundedGS models trained at each image size. The thresholds are those of AbsGS (absolute gradient $0.0001$, as in BoundedGS) and of 3DGS (gradient $0.0002$), with both gradients averaged in one pass over the training views. The vertical axis is magnified below its break.}
\label{fig:growth}
\end{figure}
\begin{figure}[!t]
\centering
\includegraphics[width=\columnwidth]{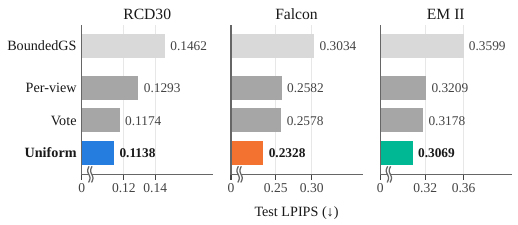}
\caption{\textbf{Highest individual scores against uniform placement.} Test LPIPS at full resolution, before and after the same number of new Gaussians is added to the frozen BoundedGS model. Vote and Per-view take the highest individual scores, and Uniform uses no score. The axis is broken between 0 and its first tick.}
\label{fig:scores}
\end{figure}
\subsection{Densification by Individual Scores}\label{sec:stack}
During training, memory-bounded methods densify the Gaussians whose gradient exceeds the threshold of 3DGS~\cite{clm2026,gsscale2026,grendel2025} or that of AbsGS~\cite{boundedgs2026,ye2024absgs}.
In BoundedGS models, about a tenth of the Gaussians exceeded the threshold of AbsGS at about 1M pixels, half at full resolution on RCD30, and almost all on Falcon and EM~II (Fig.~\ref{fig:growth}).
Fewer than $5\%$ exceeded the threshold of 3DGS. At full resolution, however, these Gaussians covered only $17\%$ to $22\%$ of the area covered by the same number of randomly placed Gaussians of the same sizes.
At full resolution, neither threshold thus selects a small set of distinct Gaussians.

To separate the selection from the optimization, we tested the choice of budgeted methods alone, a fixed number of Gaussians with the highest individual scores.
Three placement rules each added the same number of new Gaussians, the budget of Sec.~\ref{sec:planning}, to the frozen BoundedGS model.
The rules differ only in the positions, with the same scales, initialization, and fine-tuning.
Vote selects the positions where most views have high-error pixels, as in SuperGS~\cite{supergs2025}, and detects these pixels with the test of FastGS~\cite{fast2026}.
Per-view selects the positions where single views have their largest errors, as in Gaussians on a Diet~\cite{diet2026}.
Uniform places the new Gaussians at random, without a score.
If the scores select well, Vote and Per-view must be better than Uniform.

Both were worse on every test view of the three datasets (Fig.~\ref{fig:scores}).
They were also worse on all $15$ test views of the RCD30 model of CLM~\cite{clm2026}, by $0.027$ and $0.034$ in LPIPS.
Both rules put most of their Gaussians on a small part of the surface.
On Falcon and EM~II, they left about three quarters of it without a new Gaussian, against less than a quarter for uniform placement.
Each new Gaussian had $9$ to $13$ times as many other new Gaussians within its footprint as expected for a random spread.
The rules put many Gaussians on the details with the largest errors and none on fainter ones.

The rules tied where there were enough Gaussians for every detail, within $0.0001$ LPIPS of one another at quarter resolution on RCD30.
At full resolution, where the details outnumber the Gaussians, the gain of a new Gaussian shrinks when the Gaussians selected with it already explain its detail.
No individual score accounts for this reduction.
A method for UHR images must therefore meet two requirements.
It must select each new Gaussian by what it adds beyond the others, and it must fill GPU memory with Gaussians.
\section{Method}\label{sec:method}
UHR-GS meets both requirements.
It freezes a trained model, which then needs no gradients, and adds $K$ new Gaussians to it.
It ranks the candidates by their marginal gain, which it computes from one mean residual on the scene surface.
It then keeps the first $K$ candidates of this ranking, as many as fit in GPU memory, and fine-tunes them.
\subsection{Marginal Gain}\label{sec:marginal}
The \emph{marginal gain} of candidate $j$ is
\begin{equation}
G(j\mid S)=G(S\cup\{j\})-G(S),
\label{eq:marginal}
\end{equation}
where $S$ is the set of candidates selected before $j$.
Without overlap, $G(j\mid S)=G(\{j\})$, the individual gain, so the two rankings differ only where candidates overlap, where densification places redundant Gaussians.

This ranking follows greedy subset selection~\cite{das2011submodular}.
Two candidates can each have high individual gain, yet selecting one can leave little for the other to explain.
UHR-GS approximates marginal gain using matching pursuit~\cite{mallat1993pursuit} and does not inherit the approximation guarantees of forward regression.

The gain \eqref{eq:marginal} is a sum over every pixel of every training view, and rendering these views for every candidate is infeasible at UHR, so we make two approximations.
We replace all views with one residual on the scene surface, and we approximate $G(j\mid S)$ by $G(j\mid\{k\})$, where $k$ is the candidate of $S$ that explains most of $j$.

\subsection{Mean Residual}\label{sec:fusion}
For the squared error and new Gaussians on the surface, the gain depends on the views only through one residual per point of the surface.
Aerial images are taken from above, so we represent the surface of the model as a height field over a ground grid with cells of one ground pixel at full resolution.
In each training view, the surface lies at the depth where the alpha accumulated by the model reaches one half, and the height field keeps the front-most of these surfaces.
At the surface point of each cell, view $v$ has the signed residual $r_v$, the image minus the rendering, and the weight $w_v$, the alpha accumulated there.
The weight is zero where the cell is outside the view or occluded.
We model a new Gaussian with footprint $\phi$ on the grid and amplitude $a$ as adding $a\phi$ to every view.
The weighted squared error at each cell then splits as
\begin{equation}
\sum_v w_v(r_v-a\phi)^2=\sum_v w_v(r_v-\bar r)^2+W(\bar r-a\phi)^2,
\label{eq:fusion}
\end{equation}
where $W=\sum_v w_v$ and $\bar r=\sum_v w_vr_v/W$ is the \emph{mean residual}.
No Gaussian of this form can reduce the first term, the part of the residual that differs between the views.
The marginal gain of a new Gaussian is therefore its gain on $\bar r$ after the selected Gaussians are subtracted.
This additive form is exact where all views see the same footprint, accumulated alpha, and surface color behind the Gaussian, as for markings on flat ground.
It is approximate where these change, as at roof edges.

In one pass over the views, we compute $\bar r$, $W$, and an estimate of the variance $\sigma^2$ of $\bar r$ from the spread of the residuals.
Many cells are seen by few views, so we moderate this estimate with an empirical-Bayes prior~\cite{smyth2004ebayes}.

\subsection{Placement Without Redundancy}\label{sec:placement}
On this grid, we place a new Gaussian only where the mean residual contains detail not yet explained by the Gaussians placed before it.
To find such detail, we model $\bar r$ within the footprint $\phi_j$ of candidate $j$, its rendered image on the grid, as $\phi_j$ times an amplitude plus a color plane that absorbs slower variation and noise.
We test whether the amplitude is zero with the likelihood-ratio statistic
\begin{equation}
\Lambda_j=\sum_c\frac{\big(\sum_u t_j\bar r_c/\sigma^2\big)^2}{\sum_u t_j^2/\sigma^2},
\label{eq:score}
\end{equation}
where $\bar r_c$ is color channel $c$ of $\bar r$, the inner sums run over the cells $u$, each with one $\sigma^2$ for all channels, and $t_j$ is the footprint without its best-fitting plane, weighted by the footprint.
The statistic is also the reduction of the squared error of $\bar r$ at the best amplitude, with each cell weighted by $1/\sigma^2$, and thus the gain of the candidate relative to the noise.
Like $W$, this weight grows with every view of a cell, and it also falls where these views disagree, as on moving cars.
Without detail, $\Lambda_j\sim\chi^2_3$, one degree of freedom per color channel, but neighboring cells are correlated and other details add clutter.
We therefore divide $\Lambda_j$ by $\max(1,m_j/m)$, where $m_j$ is its local median and $m$ the median of $\chi^2_3$.

We rank the candidates in two rounds.
First, we take the maxima of $\Lambda_j$ over positions and scales, as in scale-space detection~\cite{lindeberg1998scale}, and fit a Gaussian to each by maximum likelihood.
A maximum must exceed every candidate whose test has a squared correlation of more than one half with its own, so each detail has one candidate instead of one per pixel.
Second, we test each maximum $j$ again after subtracting from $\bar r$ the fitted Gaussian of the stronger first-round maximum $k$ that explains most of $j$, as in matching pursuit~\cite{mallat1993pursuit}, so the second statistic measures $G(j\mid\{k\})$.
The second round also tests the maxima at single scales passed over by the first round, because one of them can explain the residual left by a stronger maximum.
We place the maxima of the second statistic in decreasing order up to the budget.

Each new Gaussian has its mean on the surface, the fitted covariance, a small extent along the normal of the grid, and a view-independent color.
A Gaussian blends its color into a pixel in proportion to its alpha, so the range of valid colors bounds the amplitude of one Gaussian.
Only the part of the fitted amplitude within this bound enters the ranking.
In \emph{fitted initialization}, each Gaussian starts with the color of its fit and the smallest opacity for which this color is valid.
In \emph{gray initialization}, all new Gaussians instead start with the same gray color and opacity.

\subsection{Budget from GPU Memory}\label{sec:planning}
To fill GPU memory, we place as many new Gaussians as fit in memory during fine-tuning, and we plan this number $K$ before fine-tuning starts.
Fine-tuning renders the new Gaussians together with the frozen model and updates their color, opacity, position, scale, and rotation under the loss of 3DGS.
Each update uses one training image, and fine-tuning has no densification, pruning, or optimizer reset.
The number of Gaussians is therefore fixed, and the peak memory of an update with $K$ new Gaussians is $P(K)=P_0+bK+U(K)$, where $P_0$ holds the frozen model and the images, $b$ the parameters, gradients, and optimizer state of one new Gaussian, and $U(K)$ the update itself, which we measure on the training image in which the most new Gaussians are visible.
The budget is the largest number of new Gaussians that fits in the available GPU memory $M$,
\begin{equation}
K(M)=\max\{K\mid P(K)\le M\},
\label{eq:plan}
\end{equation}
which we find by bisection.
A new Gaussian has a view-independent color, and the frozen model needs no gradients, so $b$ is only $269$ bytes, $45$ of them for a fixed copy of the initial Gaussian.
We load the grid in tiles that fit in GPU memory when we compute the mean residual and place the Gaussians.
\section{Experiments}\label{sec:experiments}
\begin{table*}[!t]
\centering\footnotesize
\caption{Comparison on One $24$ GiB GPU at Full Resolution}
\label{tab:main}
\renewcommand{\pending}[1]{\textcolor{red}{\textsf{P}}}
\setlength{\tabcolsep}{1.1pt}
\newcommand{\metricheaders}{\scriptsize LPIPS$\downarrow$ & \scriptsize SSIM$\uparrow$ & \scriptsize PSNR$\uparrow$ & \scriptsize FRC$\downarrow$ & \scriptsize Time (h)}
\begin{tabularx}{\textwidth}{@{}l*{3}{YYYYc}@{}}
\toprule
 & \multicolumn{5}{c}{RCD30 ($61$M)} & \multicolumn{5}{c}{Falcon ($196$M)} & \multicolumn{5}{c}{EM~II ($340$M)}\\
\cmidrule(lr){2-6}\cmidrule(lr){7-11}\cmidrule(lr){12-16}
\scriptsize Method & \metricheaders & \metricheaders & \metricheaders\\
\midrule
\multicolumn{16}{@{}l}{\textbf{General-purpose 3DGS}}\\
3DGS & \multicolumn{5}{c}{OOM} & \multicolumn{5}{c}{OOM} & \multicolumn{5}{c}{OOM}\\
Scaffold-GS & 0.3741 & 0.7979 & 26.76 & 8.72 & 13:11 & \multicolumn{5}{c}{OOM} & \multicolumn{5}{c}{OOM}\\
\midrule
\multicolumn{16}{@{}l}{\textbf{Memory-bounded 3DGS}}\\
CLM & 0.2566 & 0.8406 & 28.03 & 4.73 & 6:36 & \multicolumn{5}{c}{OOM} & \multicolumn{5}{c}{OOM}\\
InfiniGS & 0.1955 & 0.8652 & \third{29.65} & 3.84 & 9:39 & \third{0.2999} & 0.6763 & 22.93 & 5.22 & 27:36 & \third{0.3422} & 0.6229 & 22.64 & 5.42 & 65:22\\
BoundedGS & \third{0.1462} & \first{0.8790} & 29.63 & \third{3.63} & 3:20 & 0.3034 & \second{0.7207} & \second{23.94} & \third{4.28} & 4:27 & 0.3599 & \second{0.6548} & \second{23.15} & \third{4.36} & 7:30\\
\midrule
\multicolumn{16}{@{}l}{\textbf{UHR-GS (Ours)}}\\
CLM + UHR-GS & 0.1628 & 0.8411 & 28.22 & 3.94 & 7:34 & \multicolumn{5}{c}{OOM} & \multicolumn{5}{c}{OOM}\\
InfiniGS + UHR-GS & \second{0.1182} & \third{0.8688} & \first{29.89} & \second{3.59} & 10:43 & \second{0.2241} & \third{0.7120} & \third{23.35} & \second{3.72} & 29:20 & \second{0.2701} & \third{0.6495} & \third{22.88} & \second{4.03} & 66:24\\
BoundedGS + UHR-GS & \first{0.1097} & \second{0.8752} & \second{29.66} & \first{3.44} & 4:16 & \first{0.1979} & \first{0.7570} & \first{24.25} & \first{3.09} & 6:09 & \first{0.2556} & \first{0.6841} & \first{23.40} & \first{3.30} & 8:37\\
\bottomrule
\end{tabularx}
\end{table*}
\subsection{Setup}\label{sec:setup}
We evaluated all methods on the datasets of Table~\ref{tab:data}, each on one RTX 3090 with $24$ GiB ($25.77$ GB).
We held out every eighth image of RCD30, as in 3DGS, and the six images of Falcon and EM~II closest to the scene center, from at least two flight strips.
We measured SSIM~\cite{wang2004ssim} and PSNR on the full frames and LPIPS with AlexNet~\cite{zhang2018lpips} on tiles of at most $1024\times1024$ pixels.
To measure detail that matches the image, we computed the Fourier ring correlation (FRC)~\cite{koho2019frc} between each rendering and its image, pooled over tiles of $1024\times1024$ pixels. The FRC resolution is the period in pixels at which this correlation first falls below $0.5$.
We also report paired $95\%$ bootstrap intervals over the views, and the time of the whole training in hours and minutes.
In Tables~\ref{tab:main} and~\ref{tab:rules}, red, orange, and yellow mark the three best values of each column before rounding, and ties share a rank.

We ran 3DGS, Scaffold-GS~\cite{lu2024scaffold}, CLM, and BoundedGS at full resolution with their official code and default settings.
AbsGS and Grendel-GS ran out of memory as well and are not listed.
The code of InfiniGS~\cite{liu2026infinigs} is not public, so we reimplemented InfiniGS from its paper.
On RCD30 and EM~II, InfiniGS had an added half-resolution stage, so that each stage doubled the resolution.
For BoundedGS, we took the better of the default budget of $12$M Gaussians and the budget that fills $95\%$ of the GPU, and for InfiniGS the best of densification thresholds a factor of two apart.

For UHR-GS, we froze the BoundedGS model of Table~\ref{tab:main} and planned the budget for $24$ GB of the $25.77$ GB.
This budget gave $59.97$M, $53.06$M, and $40.48$M new Gaussians on RCD30, Falcon, and EM~II, $4.8$, $4.4$, and $3.6$ times the $12.49$M, $12.00$M, and $11.25$M held by the model.
Fine-tuning ran $32$ epochs under the loss $0.8$ L1 plus $0.2$ D-SSIM.

\subsection{Comparison Within One GPU}\label{sec:main}
On one $24$ GiB GPU, BoundedGS + UHR-GS achieved a better LPIPS, PSNR, and FRC resolution than every method without UHR-GS on every dataset, and the best SSIM on Falcon and EM~II (Table~\ref{tab:main}).
UHR-GS reduced mean LPIPS relative to BoundedGS by $25\%$, $35\%$, and $29\%$ on RCD30, Falcon, and EM~II, respectively, with improvements on every test view.
The period resolved on the ground, FRC resolution times GSD, shrank from $12.3$, $38.9$, and $37.9$ cm to $11.7$, $28.1$, and $28.7$ cm, so the added detail matches the images.
For HD maps, we also extracted thin bright marks on the ground, such as road markings, from each rendering and its test image with a white top-hat filter.
Within $2$ px of the marks of the test images, UHR-GS reached F1 scores of $0.928$, $0.868$, and $0.847$, against $0.925$, $0.789$, and $0.780$ for BoundedGS, and was above BoundedGS and uniform placement on $26$ of the $27$ test views.
Periods below the FRC resolution of BoundedGS account for only $2.4\%$ to $11.4\%$ of its squared error, so the PSNR rose by at most $0.31$ dB.
The new Gaussians fit in the same GPU, at a peak of at most $23.96$ GB, and added $15\%$ to $38\%$ to the training time.

\begin{figure}[!t]
\centering
\setlength{\qW}{0.494\linewidth}\setlength{\qH}{0.5328\qW}%
\newcommand{\qmarks}{%
\draw[red,line width=0.8pt,dash pattern=on 3pt off 2pt] ({0.43214*\qW},{-0.54361*\qH}) rectangle ({0.86789*\qW},{-0.92752*\qH});%
\draw[blue,line width=0.8pt,dash pattern=on 3pt off 2pt] ({0.79587*\qW},{-0.10772*\qH}) rectangle ({0.91520*\qW},{-0.33167*\qH});%
\draw[blue,line width=0.8pt,dash pattern=on 3pt off 2pt] ({0.08204*\qW},{-0.26593*\qH}) rectangle ({0.21522*\qW},{-0.77581*\qH});%
\draw[red,line width=0.8pt,dash pattern=on 3pt off 2pt] ({0.56212*\qW},{-0.01800*\qH}) rectangle ({0.77307*\qW},{-0.34391*\qH});%
}%
\newcommand{\qcellm}[2]{\vbox{\offinterlineskip\hbox{\begin{tikzpicture}[inner sep=0pt,outer sep=0pt]\useasboundingbox (0,0) rectangle (\qW,-\qH);\node[anchor=north west] at (0,0) {#1};\qmarks\end{tikzpicture}}\hbox to \qW{\hss\footnotesize\vrule height 7.5pt depth 2.5pt width 0pt #2\hss}}}%
\leavevmode\qcellm{\includegraphics[width=\qW,height=\qH]{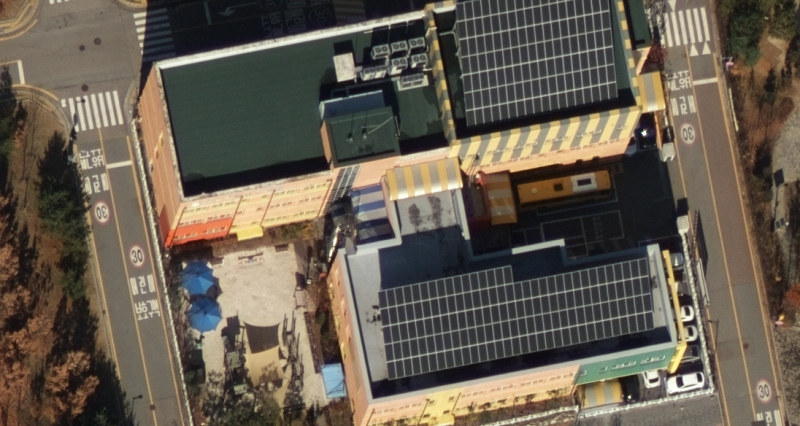}}{GT}\hspace{0.012\linewidth}\qcellm{\includegraphics[width=\qW,height=\qH]{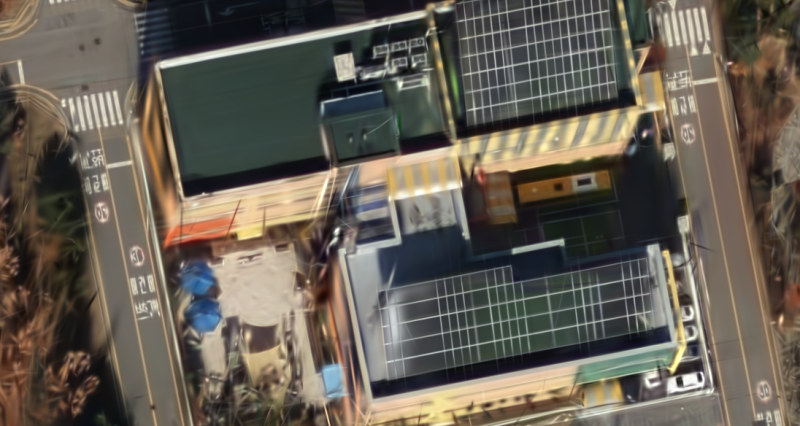}}{BoundedGS}\par\vspace{2pt}%
\leavevmode\qcellm{\includegraphics[width=\qW,height=\qH]{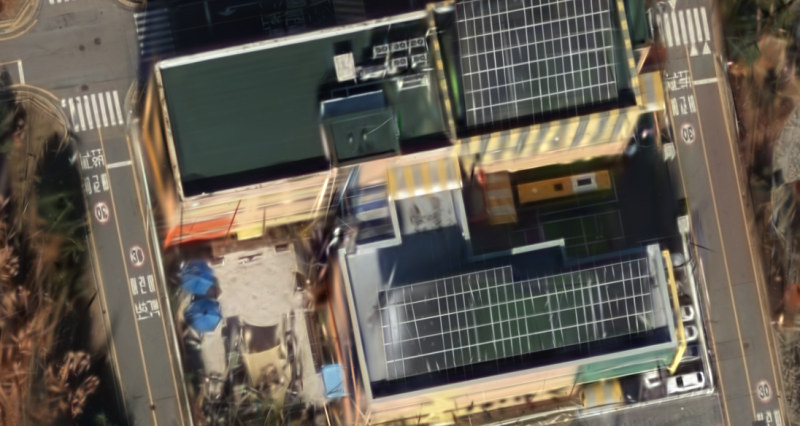}}{Uniform}\hspace{0.012\linewidth}\qcellm{\includegraphics[width=\qW,height=\qH]{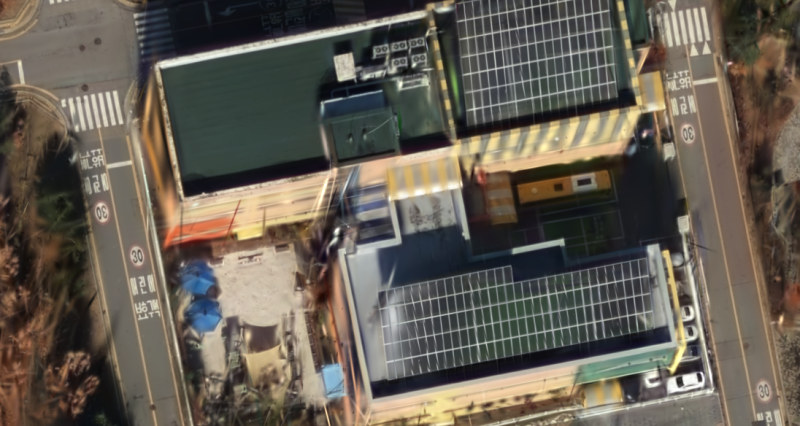}}{\textbf{UHR-GS (Ours)}}\par%
\caption{\textbf{Placement at the same number of new Gaussians.} In this EM~II test region, UHR-GS renders the solar panel grids (red) and road markings (blue) sharply, whereas BoundedGS alone and uniform placement blur them.}%
\label{fig:qual}
\end{figure}

Most of the Gaussians of UHR-GS are new, so two controls separate their number from their placement.
First, uniform placement of the same number of new Gaussians lowered the LPIPS by $22\%$, $23\%$, and $15\%$, less than UHR-GS on all three datasets (Table~\ref{tab:rules} and Fig.~\ref{fig:qual}).
Second, the reference of Sec.~\ref{sec:binds}, BoundedGS trained beyond GPU memory, reached an LPIPS of $0.1350$, $0.2662$, and $0.3166$, above that of UHR-GS on every dataset.
With only as many new Gaussians as the model holds and gray initialization, UHR-GS already reached $0.1266$, $0.2550$, and $0.3149$, at or below this reference, in a model file $12\%$ to $23\%$ smaller.
UHR-GS also resolved a finer period than this reference, by $0.63$ and $0.48$ px on all $6$ test views of Falcon and EM~II and by $0.07$ px on RCD30, with a $95\%$ interval above zero.
Uniform placement stayed within $0.25$ px of the reference.
The number of new Gaussians alone thus yields the detail of this reference, and their placement by the marginal gain adds finer detail.
When BoundedGS was trained for as long as UHR-GS, its LPIPS changed by at most $0.0006$, so longer training does not explain the gain.

UHR-GS needs only a trained model and the training images, so we also applied it to the models of CLM~\cite{clm2026} and InfiniGS on the same GPU.
UHR-GS lowered the LPIPS of the CLM model and of the three InfiniGS models on every test view (Table~\ref{tab:main}).
On each of these four models, its placement was also better than uniform placement of as many new Gaussians on every test view.

\begin{table}[!t]
\centering\footnotesize
\caption{Placement Rules at $K(M)$ New Gaussians}
\label{tab:rules}
\renewcommand{\pending}[1]{\textcolor{red}{\textsf{P}}}
\setlength{\tabcolsep}{3pt}
\begin{tabularx}{\linewidth}{@{}l*{4}{c}YYY@{}}
\toprule
 & \multicolumn{4}{c}{Parts of UHR-GS} & \multicolumn{3}{c}{LPIPS$\downarrow$}\\
\cmidrule(lr){2-5}\cmidrule(l){6-8}
Placed by & $\bar r$ & Max. & Marg. & Init. & RCD30 & Falcon & EM~II\\
\midrule
Per-cell & \checkmark &  &  &  & 0.1215 & 0.2483 & 0.3071\\
Per-cell + NMS & \checkmark &  &  &  & 0.1132 & 0.2357 & 0.2946\\
Gradient sampling &  &  &  &  & 0.1215 & 0.2320 & 0.3021\\
Uniform &  &  &  &  & 0.1138 & 0.2328 & 0.3069\\
\midrule
\multirow{3}{*}{UHR-GS (Ours)} & \checkmark & \checkmark &  &  & \third{$0.1125^{\dagger}$} & \third{0.2089} & \third{0.2757}\\
 & \checkmark & \checkmark & \checkmark &  & \second{0.1097} & \second{0.2046} & \second{0.2701}\\
 & \checkmark & \checkmark & \checkmark & \checkmark & \first{0.1097} & \first{0.1979} & \first{0.2556}\\
\bottomrule
\end{tabularx}
\par\vspace{2pt}{\raggedright$^{\dagger}$\,RCD30 had only $47.8$M first-round maxima ($K(M)=59.97$M).\par}
\end{table}
\subsection{Placement at the Same Number of Gaussians}\label{sec:sites}
We compared placement rules on the frozen BoundedGS model (Table~\ref{tab:rules}).
Per-cell takes the highest individual scores, as Vote and Per-view of Fig.~\ref{fig:scores} do, and ranks single cells by $\bar r^2/\sigma^2$.
Gradient sampling, the rule of BoundedGS, samples the positions in proportion to the gradient.
All rules had the same fine-tuning, and rules without maxima took the scales of UHR-GS in the same proportions.
Rules without fitted initialization (Init.) use gray initialization.

No rule that takes the highest individual scores alone was better than uniform placement on any dataset.
Even Per-cell, which uses the mean residual of UHR-GS, was worse on every test view of RCD30 and Falcon and tied with uniform placement on EM~II.
Its highest cells cluster on the same details, with $6.3$ times as many other new Gaussians within a footprint as expected for a random spread.
To remove this clustering, Per-cell + NMS suppresses cells with overlapping footprints. Its LPIPS was below that of Per-cell but above that of UHR-GS with both rounds on every test view.
The maxima of $\Lambda_j$ give one candidate per detail and reduced the overlap to $0.68$ times that of a random spread. With these candidates, placement from the same mean residual was better than uniform placement on every test view.
On RCD30, the second round reduced mean LPIPS by $0.0007$ (from $0.1125$ to $0.1118$) at a fixed count of $47.8$M new Gaussians. Using both rounds at the full budget of $59.97$M yielded $0.1097$.
At $K(M)$, the reductions were $0.0043$ on Falcon and $0.0056$ on EM~II.
At matched counts, LPIPS improved on every test view, and all three $95\%$ bootstrap intervals for the mean reductions lay above zero.
With another seed and view order and fitted initialization for both rules, the mean gain on Falcon remained $0.0043$, with improvements on all six test views.

A Gaussian selected by its marginal gain keeps its gain in the presence of the Gaussians selected before it.
We tested this on Falcon by rendering each new Gaussian in the training views with and without the overlapping Gaussians ranked before it.
At the median, these Gaussians left the gain of a UHR-GS Gaussian intact and reduced that of a Per-cell Gaussian to $65\%$ and of a Vote Gaussian to $70\%$.
This gain at the best amplitude of each Gaussian also decreased along the ranking of UHR-GS. Over $2000$ Gaussians sampled across the ranking, the median gain of the first tenth was seven times that of the last tenth, with a rank correlation of $0.33$.

With the marginal gain, new Gaussians also reach the faint details missed by the highest individual scores.
We split the tiles of the test views into tiles with strong and with faint detail, at the median power of the test images at periods of at most $8$ px.
On Falcon, Vote was worse than uniform placement by $0.036$ in LPIPS on the tiles with faint detail and by $0.013$ on those with strong detail. So were Per-view and Per-cell.
UHR-GS was better than uniform placement on both kinds of tiles in every test view of the three datasets.

\begin{figure}[!t]
\centering
\includegraphics[width=\columnwidth]{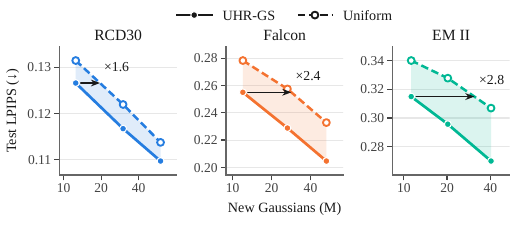}
\caption{\textbf{Uniform placement and UHR-GS at three numbers of new Gaussians.} Test LPIPS after adding the new Gaussians to the BoundedGS model at full resolution. The three numbers are as many as the model holds, half of the budget $K(M)$, and $K(M)$. Each arrow gives the multiple of the first number at which uniform placement reaches the LPIPS of UHR-GS there.}
\label{fig:count}
\end{figure}
At each of three numbers of new Gaussians, UHR-GS had a lower LPIPS than uniform placement on every test view of the three datasets, with gray initialization for both rules (Fig.~\ref{fig:count}).
On Falcon and EM~II, UHR-GS with half of $K(M)$ even had a lower LPIPS than uniform placement with all of $K(M)$ on all $6$ test views.
On RCD30, it was worse on all $15$ test views.
The model of RCD30 has $7.1$ details per Gaussian, the candidates detected by UHR-GS divided by the Gaussians in the model, against $23.3$ and $24.7$ on Falcon and EM~II.
Placing the new Gaussians by their marginal gain thus outweighs doubling their number where the details far outnumber the Gaussians.

To test UHR-GS with less GPU memory, we retrained BoundedGS at the smaller full-resolution budgets of Table~\ref{tab:budget}.
We limited GPU memory to $12$~GiB for RCD30 and $16$~GiB for Falcon and EM~II, with one exception.
Fusing the $340$M-pixel views of EM~II onto the grid required more than $16$~GiB, so we ran this step without a cap.
Under these settings, UHR-GS reduced mean LPIPS from $0.1751$, $0.3522$, and $0.4079$ to $0.1296$, $0.2318$, and $0.2996$, respectively.
On every test view, UHR-GS achieved lower LPIPS than both BoundedGS on $24$ GiB and uniform placement of the same number of new Gaussians under the same memory limits.

\begin{figure}[!t]
\centering
\includegraphics[width=\columnwidth]{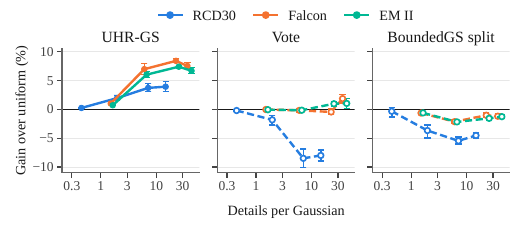}
\caption{\textbf{Gain over uniform placement by the details per Gaussian.} LPIPS gain of each placement rule over uniform placement with the same number of new Gaussians, in percent, with its $95\%$ interval over the test views as a vertical line. Each panel shows one rule, and each line the BoundedGS models of one dataset at quarter, half, and full resolution and, rightmost, at full resolution with the smaller budget of Table~\ref{tab:budget}.}
\label{fig:place}
\end{figure}
\subsection{Details per Gaussian}\label{sec:resolution}
If the placement matters because the details outnumber the Gaussians, the LPIPS gain of UHR-GS over uniform placement must grow with the details per Gaussian and vanish where the Gaussians suffice.
We tested this on BoundedGS models trained at quarter, half, and full resolution, and at full resolution also with the smaller budget of Table~\ref{tab:budget} (Fig.~\ref{fig:place}).
To each model, we added as many new Gaussians as it holds, or every candidate detected by UHR-GS if there are fewer, with gray initialization, and we evaluated it at its training resolution.
BoundedGS split places each new Gaussian where BoundedGS would place a child of a random Gaussian.

At quarter resolution on RCD30, there was less than one detail per Gaussian, and the rules of Fig.~\ref{fig:place} and uniform placement differed less than two runs of one rule do.
With other seeds and view orders, two such runs differed in LPIPS by at most $0.0013$ on RCD30 and Falcon at full resolution.
From quarter to full resolution, the gain of UHR-GS over uniform placement grew with the details per Gaussian on every dataset.
With the smaller budgets of Table~\ref{tab:budget}, the details per Gaussian rose further while the gain held, so it saturates where the details far outnumber the Gaussians.
Over the twelve models, the gain has a rank correlation of $0.82$ with the details per Gaussian and of $0.81$ with the pixels of one image per Gaussian, which need no detector.
Vote and BoundedGS split showed no such gain and were worse than uniform placement on most models.
At this smaller addition, Vote beat uniform placement on only two of the twelve models.
The placement rule is therefore irrelevant where the Gaussians suffice for every detail, and it matters on UHR aerial images.

\section{Conclusion}\label{sec:conclusion}\label{sec:limitations}
We presented, to our knowledge, the first analysis of 3DGS on images of more than $300$M pixels.
It showed that UHR images, unlike images of about 1M pixels, hold more details than the Gaussians that fit in GPU memory.
On these images, Gaussians with the highest individual scores were worse than uniformly placed ones.
We then introduced UHR-GS, which selects new Gaussians by their marginal gain, computed from one mean residual, and adds as many as GPU memory allows.
On one $24$ GiB GPU, UHR-GS achieved the best LPIPS on images of 61M to 340M pixels, $4\%$ to $17\%$ below uniform placement of as many new Gaussians, improved the models of three memory-bounded methods, and resolved finer detail than BoundedGS trained beyond GPU memory.
At UHR, the detail of a model thus depends on which Gaussians fill this memory, not only on how many.

The new Gaussians cost rendering speed and storage.
At about 1M pixels, rendering with them stayed interactive, at $19$ to $22$ frames per second against $41$ to $65$ without. The file size grew by a factor of $1.8$ to $2.1$.
The height field cannot represent details on steep facades, so UHR-GS places no new Gaussian there, and most of the small SSIM drop on RCD30 lay where the height changes steeply.
UHR-GS adds Gaussians to a frozen model, so it raised the PSNR of BoundedGS by at most $0.31$ dB and changed its SSIM by at most $0.04$, whereas it lowered the LPIPS by $25\%$ to $35\%$.


\begin{thebibliography}{10}
\providecommand{\url}[1]{#1}
\csname url@rmstyle\endcsname
\providecommand{\newblock}{\relax}
\providecommand{\bibinfo}[2]{#2}
\providecommand\BIBentrySTDinterwordspacing{\spaceskip=0pt\relax}
\providecommand\BIBentryALTinterwordstretchfactor{4}
\providecommand\BIBentryALTinterwordspacing{\spaceskip=\fontdimen2\font plus
\BIBentryALTinterwordstretchfactor\fontdimen3\font minus \fontdimen4\font\relax}
\providecommand\BIBforeignlanguage[2]{{%
\expandafter\ifx\csname l@#1\endcsname\relax
\typeout{** WARNING: IEEEtran.bst: No hyphenation pattern has been}%
\typeout{** loaded for the language `#1'. Using the pattern for}%
\typeout{** the default language instead.}%
\else
\language=\csname l@#1\endcsname
\fi
#2}}

\bibitem{kerbl2023gaussiansplatting}
B.~Kerbl, G.~Kopanas, T.~Leimk{\"u}hler, and G.~Drettakis, ``{3D Gaussian Splatting for Real-Time Radiance Field Rendering},'' \emph{ACM Trans. Graph.}, vol.~42, no.~4, pp. 1--14, 2023.

\bibitem{keetha2024splatam}
N.~Keetha, \emph{et~al.}, ``{SplaTAM: Splat, Track \& Map 3D Gaussians for Dense RGB-D SLAM},'' in \emph{Proc. IEEE/CVF Conf. Comput. Vis. Pattern Recognit. (CVPR)}, 2024, pp. 21\,357--21\,366.

\bibitem{hong2024livgaussmap}
S.~Hong, J.~He, X.~Zheng, and C.~Zheng, ``{LIV-GaussMap: LiDAR-Inertial-Visual Fusion for Real-Time 3D Radiance Field Map Rendering},'' \emph{IEEE Robot. Autom. Lett.}, vol.~9, no.~11, pp. 9765--9772, 2024.

\bibitem{deepaerialmapper2024}
R.~Krajewski and H.~Kim, ``{DeepAerialMapper: Deep Learning-based Semi-automatic HD Map Creation for Highly Automated Vehicles},'' 2024, arXiv:2410.00769.

\bibitem{leberl2003ultracam}
F.~Leberl and M.~Gruber, ``{Flying the New Large Format Digital Aerial Camera UltraCam},'' in \emph{Photogrammetric Week '03}, D.~Fritsch, Ed.\hskip 1em plus 0.5em minus 0.4em\relax Heidelberg: Wichmann, 2003, pp. 67--76.

\bibitem{retinags2024}
B.~Li, S.~Chen, L.~Wang, K.~Liao, S.~Yan, and Y.~Xiong, ``{RetinaGS: Scalable Training for Dense Scene Rendering with Billion-Scale 3D Gaussians},'' 2024, arXiv:2406.11836.

\bibitem{liu2026infinigs}
J.~Liu, X.~Liu, Y.~Tian, Y.~Kou, and Y.~Zhang, ``{InfiniGS: Toward Efficient Ultra-High Resolution 3D Reconstruction via Gaussian Splatting},'' \emph{IEEE Trans. Vis. Comput. Graphics}, vol.~32, no.~7, pp. 7092--7106, 2026.

\bibitem{clm2026}
H.~Zhao, \emph{et~al.}, ``{CLM: Removing the GPU Memory Barrier for 3D Gaussian Splatting},'' in \emph{Proc. ACM Int. Conf. Archit. Support Program. Lang. Oper. Syst. (ASPLOS)}, 2026, pp. 377--393.

\bibitem{gsscale2026}
D.~Lee, D.~Jeong, J.~W. Lee, and H.~Yoon, ``{GS-Scale: Unlocking Large-Scale 3D Gaussian Splatting Training via Host Offloading},'' in \emph{Proc. ACM Int. Conf. Archit. Support Program. Lang. Oper. Syst. (ASPLOS)}, 2026, pp. 860--875.

\bibitem{boundedgs2026}
X.~Deng, C.~Diao, M.~Li, and D.~Xu, ``{BoundedGS: Memory-Efficient High-Resolution Training for 3D Gaussian Splatting},'' 2026, arXiv:2610.34233.

\bibitem{ye2024absgs}
Z.~Ye, W.~Li, S.~Liu, P.~Qiao, and Y.~Dou, ``{AbsGS: Recovering Fine Details in 3D Gaussian Splatting},'' in \emph{Proc. ACM Int. Conf. Multimedia (MM)}, 2024, pp. 1053--1061.

\bibitem{rotabulo2024revising}
S.~Rota~Bul{\`o}, L.~Porzi, and P.~Kontschieder, ``{Revising Densification in Gaussian Splatting},'' in \emph{Proc. Eur. Conf. Comput. Vis. (ECCV)}, 2024, pp. 347--362.

\bibitem{fast2026}
S.~Ren, T.~Wen, Y.~Fang, and B.~Lu, ``{FastGS: Training 3D Gaussian Splatting in 100 Seconds},'' in \emph{Proc. IEEE/CVF Conf. Comput. Vis. Pattern Recognit. (CVPR)}, 2026, pp. 26\,094--26\,103.

\bibitem{conegs2025}
B.~Baranowski, S.~Esposito, P.~Gscho{\ss}mann, A.~Chen, and A.~Geiger, ``{ConeGS: Error-Guided Densification Using Pixel Cones for Improved Reconstruction With Fewer Primitives},'' 2025, arXiv:2511.06810.

\bibitem{diet2026}
Y.~Zhang, \emph{et~al.}, ``{Gaussians on a Diet: High-Quality Memory-Bounded 3D Gaussian Splatting Training},'' 2026, arXiv:2604.20046.

\bibitem{supergs2025}
S.~Xie, Z.~Wang, Y.~Zhu, X.~Wang, C.~Pan, and X.~Dong, ``{SuperGS: Consistent and Detailed 3D Super-Resolution Scene Reconstruction via Gaussian Splatting},'' 2025, arXiv:2505.18649.

\bibitem{lin2024vastgaussian}
J.~Lin, \emph{et~al.}, ``{VastGaussian: Vast 3D Gaussians for Large Scene Reconstruction},'' in \emph{Proc. IEEE/CVF Conf. Comput. Vis. Pattern Recognit. (CVPR)}, 2024, pp. 5166--5175.

\bibitem{liu2024citygaussian}
Y.~Liu, C.~Luo, L.~Fan, N.~Wang, J.~Peng, and Z.~Zhang, ``{CityGaussian: Real-Time High-Quality Large-Scale Scene Rendering with Gaussians},'' in \emph{Proc. Eur. Conf. Comput. Vis. (ECCV)}, 2024, pp. 265--282.

\bibitem{vdgs2026}
H.~Yu, \emph{et~al.}, ``{VDGS: Visibility-Driven Large-Scale 3D Gaussian Splatting for Aerial Scene Reconstruction},'' 2026, arXiv:2609.23049.

\bibitem{grendel2025}
H.~Zhao, \emph{et~al.}, ``{On Scaling Up 3D Gaussian Splatting Training},'' in \emph{Proc. Int. Conf. Learn. Represent. (ICLR)}, 2025.

\bibitem{sun2025uhr}
Q.~Sun, W.~Lai, Y.~Li, and Y.~Zhang, ``{Gaussian Splatting for Large-Scale Aerial Scene Reconstruction From Ultra-High-Resolution Images},'' \emph{Comput. Graph. Forum}, vol.~44, no.~7, 2025, art. no. e70265.

\bibitem{hrgs2025}
C.~Li, \emph{et~al.}, ``{HRGS: Hierarchical Gaussian Splatting for Memory-Efficient High-Resolution 3D Reconstruction},'' 2025, arXiv:2506.14229.

\bibitem{wang2025steepgs}
P.~Wang, \emph{et~al.}, ``{Steepest Descent Density Control for Compact 3D Gaussian Splatting},'' 2025, arXiv:2505.05587.

\bibitem{birthdeath2026}
Q.~T. Hong, L.~Nguyen-Chi, and B.~T. Nguyen, ``{Birth-Death Structural Learning for 3D Gaussian Splatting},'' 2026, arXiv:2610.34344.

\bibitem{configs2026}
J.~Li, Z.~Zhou, Z.~Tan, Y.~Liu, and D.~Hu, ``{ConFi-GS: Confidence-Guided High-Frequency Injection for 3D Gaussian Splatting Super-Resolution},'' 2026, arXiv:2605.24964.

\bibitem{fang2024minisplatting}
G.~Fang and B.~Wang, ``{Mini-Splatting: Representing Scenes with a Constrained Number of Gaussians},'' in \emph{Proc. Eur. Conf. Comput. Vis. (ECCV)}, 2024, pp. 165--181.

\bibitem{efficientgs2024}
W.~Liu, \emph{et~al.}, ``{EfficientGS: Streamlining Gaussian Splatting for Large-Scale High-Resolution Scene Representation},'' \emph{IEEE MultiMedia}, vol.~32, no.~1, pp. 61--71, 2025.

\bibitem{mallick2024taming3dgs}
S.~S. Mallick, R.~Goel, B.~Kerbl, M.~Steinberger, F.~V. Carrasco, and F.~De~La~Torre, ``{Taming 3DGS: High-Quality Radiance Fields with Limited Resources},'' in \emph{Proc. SIGGRAPH Asia Conf. Papers}, 2024, pp. 1--11.

\bibitem{kheradmand2024mcmc}
S.~Kheradmand, \emph{et~al.}, ``{3D Gaussian Splatting as Markov Chain Monte Carlo},'' in \emph{Proc. Adv. Neural Inf. Process. Syst. (NeurIPS)}, 2024, pp. 80\,965--80\,986.

\bibitem{tailorgs2026}
A.~Boudaoud, J.~Liu, A.~Calotoiu, and T.~Hoefler, ``{TailorGS: Made-to-Measure Density Control for 3D Gaussian Splatting},'' 2026, arXiv:2609.31248.

\bibitem{das2011submodular}
A.~Das and D.~Kempe, ``{Submodular meets Spectral: Greedy Algorithms for Subset Selection, Sparse Approximation and Dictionary Selection},'' in \emph{Proc. Int. Conf. Mach. Learn.}, 2011, pp. 1057--1064.

\bibitem{mallat1993pursuit}
S.~Mallat and Z.~Zhang, ``{Matching Pursuits With Time-Frequency Dictionaries},'' \emph{IEEE Trans. Signal Process.}, vol.~41, no.~12, pp. 3397--3415, 1993.

\bibitem{zolanvari2019dublincity}
S.~M.~I. Zolanvari, \emph{et~al.}, ``{DublinCity: Annotated LiDAR Point Cloud and its Applications},'' 2019, arXiv:1909.03613.

\bibitem{smyth2004ebayes}
G.~K. Smyth, ``{Linear Models and Empirical Bayes Methods for Assessing Differential Expression in Microarray Experiments},'' \emph{Stat. Appl. Genet. Mol. Biol.}, vol.~3, no.~1, pp. 1--25, 2004.

\bibitem{lindeberg1998scale}
T.~Lindeberg, ``{Feature Detection with Automatic Scale Selection},'' \emph{Int. J. Comput. Vis.}, vol.~30, no.~2, pp. 79--116, 1998.

\bibitem{wang2004ssim}
Z.~Wang, A.~C. Bovik, H.~R. Sheikh, and E.~P. Simoncelli, ``{Image Quality Assessment: From Error Visibility to Structural Similarity},'' \emph{IEEE Trans. Image Process.}, vol.~13, no.~4, pp. 600--612, 2004.

\bibitem{zhang2018lpips}
R.~Zhang, P.~Isola, A.~A. Efros, E.~Shechtman, and O.~Wang, ``{The Unreasonable Effectiveness of Deep Features as a Perceptual Metric},'' in \emph{Proc. IEEE/CVF Conf. Comput. Vis. Pattern Recognit. (CVPR)}, 2018, pp. 586--595.

\bibitem{koho2019frc}
S.~Koho, G.~Tortarolo, M.~Castello, T.~Deguchi, A.~Diaspro, and G.~Vicidomini, ``{Fourier Ring Correlation Simplifies Image Restoration in Fluorescence Microscopy},'' \emph{Nat. Commun.}, vol.~10, no.~1, p. 3103, 2019.

\bibitem{lu2024scaffold}
T.~Lu, \emph{et~al.}, ``{Scaffold-GS: Structured 3D Gaussians for View-Adaptive Rendering},'' in \emph{Proc. IEEE/CVF Conf. Comput. Vis. Pattern Recognit. (CVPR)}, 2024, pp. 20\,654--20\,664.

\end{thebibliography}
\end{document}